# An evidence-traceable knowledge graph of dengue research cases

Xueying Zhang[1,2,†], Yunyi Su[1,2,†], Shuyan Cai[1,2*], Na Wei[1,2*], Bing Han[1,2], Hanyou Liu[3], Chunyang Chen[1,2], Peng Ye[4], Jiayi Chen[5]

**Affiliations**

[1] Key Laboratory of Virtual Geographic Environment, Ministry of Education, Nanjing Normal University, Nanjing, China.

[2] Jiangsu Center for Collaborative Innovation in Geographical Information Resource Development and Application, Nanjing Normal University, Nanjing, China.

[3] State Key Laboratory of Climate System Prediction and Risk Management, Nanjing Normal University, Nanjing, China.

[4] College of Civil and Transportation Engineering, Yangzhou University, Yangzhou, China.

[5] Department of Public Health Laboratory Sciences, West China School of Public Health and West China Fourth Hospital, Sichuan University, Chengdu, Sichuan 610041, China.

† These authors contributed equally to this work.

* Correspondence to Shuyan Cai or Na Wei.

**Shuyan Cai** — Email: 261302156@njnu.edu.cn; ORCID iD: https://orcid.org/0009-0006-5275-6266

**Na Wei** — Email: weina@njnu.edu.cn; ORCID iD: https://orcid.org/0009-0001-3413-4686

## Abstract

Transmission assessments of infectious diseases often rely on fragmented epidemiological, laboratory, and vector surveillance evidence with varying certainty. Existing knowledge graphs rarely represent case-level evidence, transmission assessments, and their uncertainties together. We present DRC-KG, a bilingual, evidence-traceable dataset built from 261 dengue research-case articles (138 Chinese from CNKI, 123 English from Web of Science). Using research cases as the organizing unit, we annotated knowledge units from narrative text and 348 tables, mapping them to a domain ontology aligned with BFO, GeoSPARQL, and IDO/IDODEN. We explicitly model transmission relations as identifiable instances retaining reported source–target associations, supporting evidence, and certainty qualifiers from the original studies where available, distinguishing inferred associations from confirmed pathways. DRC-KG contains 213,851 annotation records and 5,082,372 RDF triples, covering 45 countries and regions (1963–2025). Validation yielded 93.91% fact recall, 90.16% fact-level precision, Cohen’s $\kappa$ of 0.823, and 96.17% cross-language mapping accuracy. Competency-question tests yielded a 92.5% pass rate using the evidence-aware representation versus 40.0% using simplified SPO. DRC-KG enables evidence-aware retrieval and cross-case comparison.

## 1 Background & Summary

Dengue fever is an acute infectious disease caused by four serotypes of dengue virus (DENV-1–4) and transmitted primarily through the bites of *Aedes aegypti* and *Aedes albopictus* mosquitoes. Approximately half of the global population is at risk of infection.[1] A widely cited modelling study estimated approximately 390 million dengue infections annually based on data for 2010.[2] Outbreak detection, investigation, and response span multiple stages, which include surveillance and early warning, field epidemiological investigation, laboratory testing and genomic analysis, and vector control; meanwhile, outbreak information is reported across sources such as surveillance databases, outbreak notifications, and peer-reviewed publications.[3,4] Moreover, heterogeneity across these sources in recording units, temporal resolution, and field definitions complicates information integration and evidence tracing. Among these sources, peer-reviewed research-case articles provide detailed accounts of outbreak progression, epidemiological investigations, and the evidence underlying reported transmission assessments, offering a valuable source of information for constructing a traceable dataset.

A central challenge in integrating outbreak evidence lies in establishing transmission links. Because transmission is rarely observed directly, epidemiological inferences typically combine case-onset chronology, spatial distribution, exposure history, laboratory testing, and genomic analysis, with the certainty of the resulting links varying by evidence type. Kraemer et al.[5] discussed the challenges of reconstructing epidemic dynamics and the reliance of infectious disease modelling on routinely collected epidemiological data, while Lau et al.[6] highlighted difficulties associated with the availability, quality, and changing characteristics of epidemic data. Although aggregate case counts, hospitalisations, and deaths provide information on outbreak magnitude and temporal patterns, they generally do not preserve specific transmission assessments together with their reported sources, targets, and supporting evidence. Research-case articles can therefore complement aggregate surveillance data by documenting the epidemiological observations and evidence underlying reported transmission assessments.

The clinical manifestations, aetiology, and epidemiological characteristics of dengue fever have been systematically reviewed,[7] and the World Health Organisation (WHO) has summarised global dengue surveillance for 2024.[8] However, these resources are not primarily designed to represent the detailed investigative evidence associated with individual outbreaks. Existing epidemiological datasets and knowledge graphs provide different forms of structured information. The epidemiological knowledge graph eKG[3] is built from WHO Disease Outbreak News and represents outbreaks at the report level, and OpenDengue[4] compiles publicly available dengue case counts across countries and regions; both resources remain at the report or aggregate level, do not extract case-level investigative processes and reported transmission assessments with their supporting evidence and uncertainty qualifiers, and do not apply source-based validation of factual coverage. Biomedical knowledge graphs such as PrimeKG[9] and CoV2K[10] integrate heterogeneous biomedical entities and their relationships, and reviews of infectious disease modelling have discussed opportunities and challenges for integrating epidemiological data into computational analyses.[11] Related resources include a knowledge graph for arbovirus research,[12] disaster storyline extraction that structures events from news reports,[13] and the Water Health Open Knowledge Graph,[14] while literature-oriented resources such as SemMedDB[15] and the PubMed Knowledge Graph[16,17] organise semantic associations and research-related information. Although these resources provide valuable representations of outbreak events, surveillance statistics, biomedical entities, and literature-derived knowledge, the case-specific integration of investigative processes, reported transmission assessments, supporting evidence, and uncertainty qualifiers remains less extensively represented in a unified, source-traceable dataset.

Case studies on dengue fever not only document the occurrence, investigation and control of specific outbreaks, but also record the analytical judgements made by researchers. However, the evidence used to identify potential sources of infection and assess transmission routes is often incomplete, indirect or open to multiple interpretations. Consequently, the degree of certainty in the transmission assessments reported in the literature may vary depending on the available epidemiological, laboratory and genomic evidence. Organising knowledge from dengue case studies therefore has to preserve the investigative context, the assessments the original authors reached, the evidence behind them and the qualifiers that express how certain those assessments were. Retaining these together is what keeps an inferred transmission association distinct from a confirmed transmission route.

To address the aforementioned gaps in data representation, this study constructed the Dengue Research Case Knowledge Graph (DRC-KG). With individual research cases as its basic organisational unit, this graph presents the epidemiological investigation process and evidence relating to transmission. The dataset comprises 261 published dengue fever case studies, comprising 138 Chinese-language papers and 123 English-language papers, sourced from CNKI and WoS, respectively. The dataset covers 45 countries and regions and includes outbreaks occurring between 1963 and 2025. During the construction process, this study extracted and annotated entities, attributes, relationships, and conditional rules from the main text and tables, whilst retaining the original wording. All records were reviewed against the source literature, subsequently mapped to a domain ontology shared by both Chinese and English corpora, and finally instantiated as an RDF knowledge graph. The technical validation results systematically evaluated the dataset across four dimensions: completeness, reliability, consistency and usability. Regarding completeness, the fact recall rate reached 93.91% for 3,709 reference facts; regarding reliability, the inter-rater Cohen’s $\kappa$ coefficient was 0.823, with a fact-level precision of 90.16%; regarding consistency, ontology label coverage reached 100 per cent, cross-language mapping accuracy stood at 96.17 per cent, and no SHACL violations were found in the internal validation graph; regarding usability, in 40 capability-based test questions, the pass rate for fully represented answers was 92.5 per cent, whilst the pass rate for answers using a simplified subject-verb-object representation was only 40.0 per cent.

To support a consistent knowledge representation, this study reuses and extends existing higher-level and domain-specific ontologies to construct the Dengue Research Case Ontology (DRC-KG Ontology). This ontology comprises six top-level categories: time, space, things, events, relations, and research elements. Given that transmission assessment involves heterogeneous evidence with varying degrees of certainty, this study designates transmission relations as a separate, specialised category to support the unified organisation of the aforementioned knowledge. We therefore treat “Transmission Relation” as a separate specialised class and link the relevant annotation records to it through identifiable instances. Each instance can represent the reported source and target of transmission, the supporting evidence, the type of association, and any available certainty qualifier. An instance keeps the reported transmission association, its supporting evidence and the degree of certainty expressed in the original study independently addressable.

DRC-KG provides a structured, bilingual resource that links outbreak observations, investigation findings, transmission assessments and supporting evidence to a shared ontology while retaining links to the source publications. Because transmission assessments are stored as evidence-bearing records rather than as confirmed links, the dataset answers questions that aggregate surveillance data and flat triple stores cannot: which infection-source assessments rest on genomic evidence and which on travel history alone, where two studies of the same outbreak reached different conclusions, and how the certainty attached to a reported pathway relates to the evidence that was available. The annotated records and ontology-mapped representations also provide material for epidemiological information extraction, semantic interoperability and knowledge graph construction, and a basis for comparing documented prevention and control responses and synthesising epidemiological evidence across outbreaks and study settings.

# 2 Methods

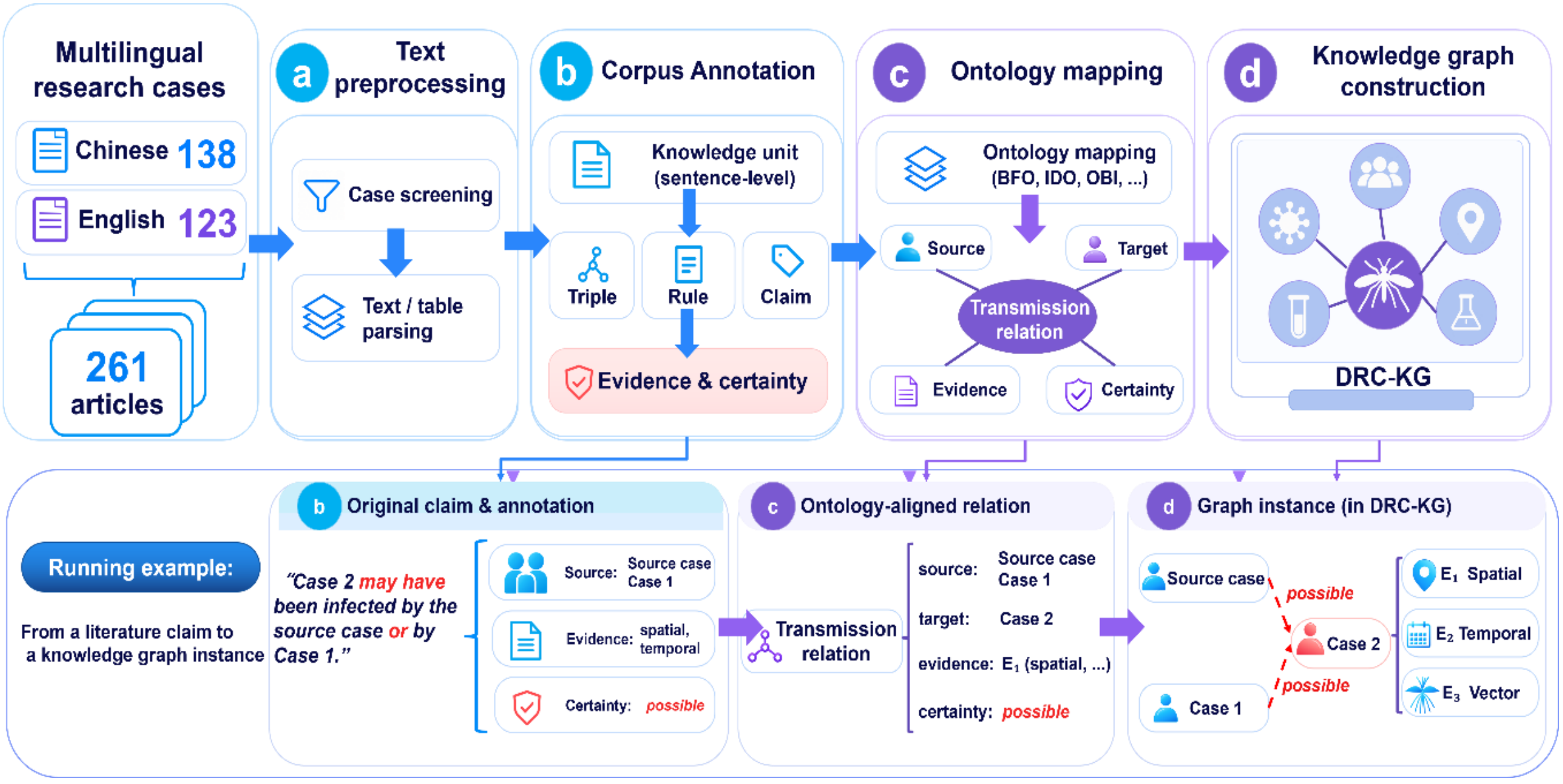

Figure 1: Construction workflow of the Dengue Research Case Knowledge Graph (DRC-KG). The workflow comprises four stages: (a) text preprocessing, including research-case screening and parsing of narrative text and tables from 138 Chinese-language and 123 English-language articles; (b) corpus annotation, in which knowledge units are annotated as triples, rules, and transmission-related claims, with supporting evidence and certainty qualifiers recorded where available; (c) ontology mapping, which aligns extracted knowledge with ontology classes, attributes, and semantic relations, including the representation of transmission-relation instances; and (d) knowledge graph construction, which integrates the ontology-mapped records into DRC-KG. The lower panel illustrates how a hypothetical infection-source statement is linked to supporting spatial, temporal, and vector-related evidence. Dashed arrows labelled “possible” indicate uncertain transmission associations rather than confirmed transmission pathways.

We constructed DRC-KG in four stages (Figure 1): literature screening and pre-processing, corpus annotation, ontology mapping, and knowledge graph instantiation. Dengue research literature was retrieved from Web of Science (WoS) and China National Knowledge Infrastructure (CNKI); after screening and eligibility assessment, 261 case study papers were included (138 in Chinese and 123 in English). Main text, tables and relevant figure captions were segmented into knowledge units for manual annotation and review. Entities, attributes, relationships and conditional rules were annotated according to the original text. Statements relating to transmission were recorded separately so that the reported “source – target” associations, supporting evidence, and any qualifiers of certainty or uncertainty could be preserved. The annotation records were then mapped to a domain-specific ontology. This ontology reused and extended elements from existing ontologies and semantic standards, including BFO, OWL-Time, GeoSPARQL and IDO/IDODEN. We checked semantic alignment and consistency through manual review and kept the original literature expressions alongside the ontology mapping labels. Finally, we organised the annotated records into interlinked structured data tables and instantiated them as an RDF knowledge graph centred on research cases and their associated events, observations and evaluations. The lower half of Figure 1 shows how transmission assessments reported in the original text are linked to their supporting evidence and certainty qualifiers.

## 2.1 Research Data

In this study, research cases were used as the basic units of data organisation. A research case refers to an investigation or analysis concerning a specific dengue outbreak, cluster of cases, or transmission process, including epidemiological investigations, laboratory testing, analyses of transmission mechanisms, and evaluations of control measures. Research articles are the documentary sources in which these studies are reported, whereas outbreak events refer to occurrences in the real world. The three concepts do not necessarily correspond on a one-to-one basis: the same outbreak may be examined in multiple articles with different research questions, methods, data, and findings. For example, Succo et al.[18] described the 2015 dengue outbreak in Nîmes, France, with an emphasis on epidemiological and entomological investigations and vector control measures. A subsequent study by Succo et al.[19] investigated the same outbreak through a serological survey to estimate the extent of infection and examine spatial clustering and transmission patterns. Conversely, a single article may analyse several outbreaks, for example a multi-year study covering successive outbreaks in one city; each outbreak is then represented as a distinct outbreak event linked to the same research case. Although both articles addressed the same outbreak, they provided different findings and supporting evidence. Accordingly, each of the 261 included research articles was treated as a separate research case, and its reported investigation findings, analytical results, transmission-related assessments, and supporting evidence were retained at the study level. All investigative findings, analyses, and observations reported within a single article regarding a specific outbreak or transmission event were consolidated under that case without further subdivision across time points or sub-regions. This organisation preserves the source and analytical context of the reported knowledge rather than treating studies of the same outbreak as duplicate records. Consequently, the 261 research cases should not be interpreted as 261 distinct outbreak events, and research cases referring to the same outbreak were not merged at the outbreak-event level.

Each research case captured the documented facts of outbreak onset, investigation, and control; the underlying data and methods; and the transmission assessments, risk factors, and conclusions reported by the authors. In each case study, we modelled outbreak onset, clinical manifestations, exposure and related processes as separate event entities, and linked each entity to its time, location and attribute information.

The sources of literature for this study were the China National Knowledge Infrastructure (CNKI) and the Web of Science Core Collection (WoS) to cover publications in both Chinese and English. A broad search strategy centred on the theme of ‘dengue fever’ was employed in both databases to identify potentially relevant studies, followed by a manual, step-by-step screening process based on the characteristics of the case studies. Following a review of titles, abstracts and full texts, this study focused on research concerning specific dengue outbreaks, clusters of cases or transmission processes. Literature meeting the inclusion criteria was required to provide extractable information on at least one of the following aspects: case characteristics, spatio-temporal distribution, epidemiological investigations, laboratory or genomic analyses, vector surveillance, environmental factors, statistical modelling, and prevention and control interventions. Studies involving multi-year observations, molecular analyses or spatio-temporal analyses were included provided that the subject of analysis was a clearly identifiable outbreak or transmission process. Basic mechanism studies unrelated to specific outbreaks, studies solely focused on the development of diagnostic methods, and routine surveillance reports lacking specific information on outbreaks were excluded. Following the above screening process, a total of 261 research papers were ultimately included, comprising 138 Chinese-language papers from CNKI and 123 English-language papers from WoS. Detailed information on the search strategy, search dates and database versions can be found in the accompanying repository metadata(Table 1).

**Table 1: Overview of Literature Data Sources.**

| Data Sources | Number of Publications | Access Identifier | Outbreak Year Range |
| --- | --- | --- | --- |
| Web of Science Core Collection (WoS) | 123 | Article DOI | 1963–2024 |
| China National Knowledge Infrastructure (CNKI) | 138 | Article DOI or CNKI Unique Identifier | 1978–2025 |

## 2.2 Ontology Modelling

To ensure that similar objects, activities, and research findings across different papers can be organised according to consistent semantics, we constructed a domain ontology tailored to research cases based on existing ontologies for infectious diseases and dengue fever. The ontology design followed the “reuse-first” principle,[20] using the dengue fever ontology IDODEN[21] as the starting point for domain concepts and extending it to incorporate recurring elements from the case corpus, such as outbreak events, exposure processes, geospatial information, transmission assessments, and research activities. Upper-level concepts are based on the Basic Formal Ontology (BFO),[22] while temporal and spatial expressions are based on the W3C Time Ontology in OWL (OWL-Time)[23] and the Open Geospatial Consortium (OGC) GeoSPARQL standard,[24] respectively. Disease- and transmission-related concepts are aligned with IDO[25] and IDODEN,[21] biological entities and symptoms primarily reference the NCBI Taxonomy[26] and SYMP,[27] and research activities, information, and evidence are organised with reference to OBI,[28] IAO,[29] SEPIO,[30] EXPO,[31] and the observation semantics of SSN/SOSA.[32] Detailed reuse and alignment mappings are provided in the ontology-definition workbooks and ontology_term_map.csv. Where existing concepts could express the knowledge, reuse or mapping was prioritised. New item concepts were added only when existing concepts could not cover the actual semantics of a case, and their cross-case reuse requirements, domain, range, and instance mappings were verified. The use of external ontologies was checked item by item against the semantics of the actual case study; concepts were not deemed semantically equivalent merely because their names were similar. The extended ontology comprises six top-level classes (Time, Space, Thing, Event, Relation, and Research Elements) and contains, in total, 103 class nodes, 217 class-scoped attribute definitions, and 154 semantic relations defined in a separate relation vocabulary (Figure 2). The 217 attribute definitions correspond to 210 distinct attribute names, as some attributes are defined for more than one ontology class.

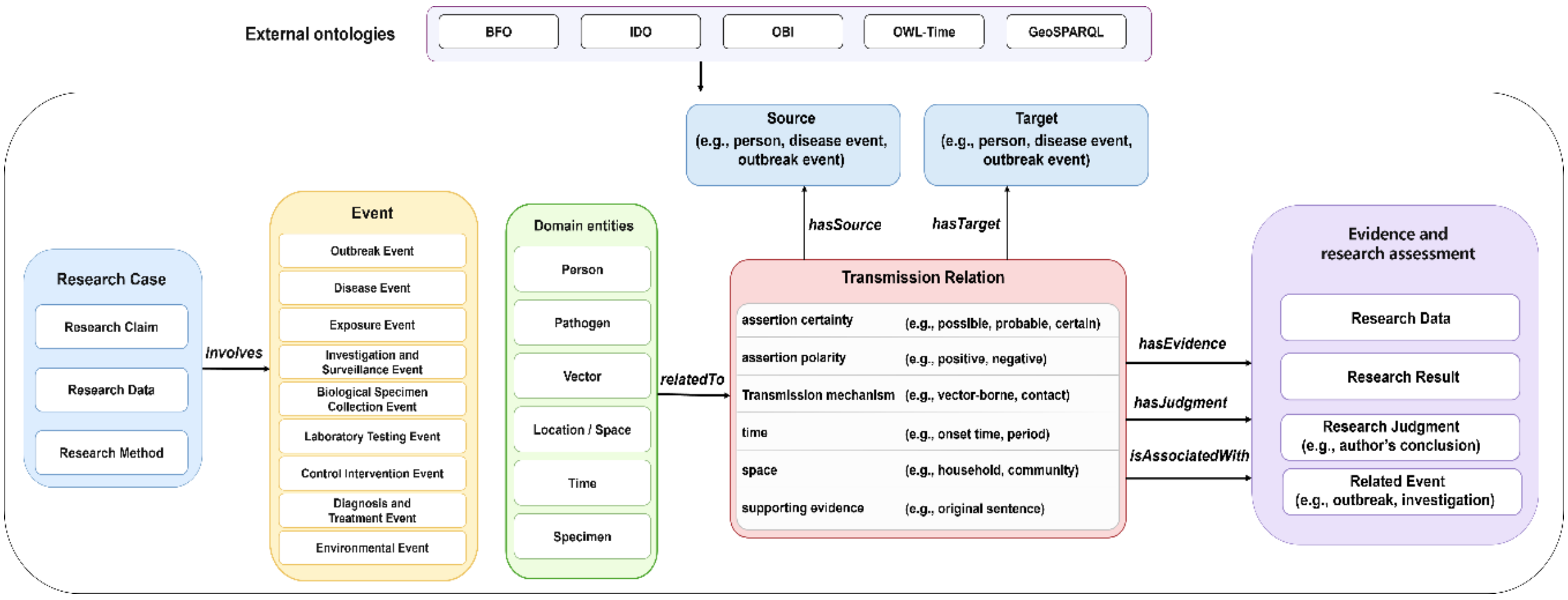

Figure 2: Overall structure of the Dengue Research Case Ontology and its evidence-aware transmission-relation model. The ontology organises research claims, data and methods by research case and links research cases to nine event categories: outbreak, disease, exposure, investigation and surveillance, biological specimen collection, laboratory testing, control intervention, diagnosis and treatment, and environmental events. Domain entities include persons, pathogens, vectors, locations or spaces, time and specimens. Transmission Relation is modelled as a distinct class linking a reported source and target through hasSource and hasTarget; its attributes record assertion certainty, polarity, transmission mechanism, time, space and supporting evidence. The evidence and research assessment component connects transmission-related assertions with research data, research results, research judgements and related events, retaining the reported evidential context without treating an inferred association as a confirmed transmission pathway. The referenced ontologies and standards shown are BFO, IDO, OBI, OWL-Time and GeoSPARQL; labelled arrows indicate representative semantic relationships.

The Time category is based on BFO’s time-region concept, using one-dimensional time regions for intervals and zero-dimensional time regions for time points, and includes periodic time classes. Existing research provided references at two levels: event chronology[33] and fact temporality.[34] Building on these approaches, DRC-KG distinguishes the time at which an event occurs, the interval over which it persists, and the time at which the knowledge is recorded, and represents each as a separate temporal qualifier so that event time and recording time are never conflated.

In terms of spatial design, the Space category includes geographic regions, physical geographic features, human geographic entities, and vector breeding sites. The superordinate geographic spatial semantics for each category referenced the geo:Feature class in GeoSPARQL,[24] while specific classifications referenced GB/T 13923-2022 (ref. 35) and GeoNames.[36] Within this category, water storage facilities, artificial water bodies and drainage features, and vector breeding sites are specifically used to organise spatial information related to Aedes mosquito breeding environments documented in the research cases.

The Thing category represents identifiable entities involved in dengue research cases, including organisms, organisations, diseases, clinical manifestations, biological samples, prevention and control supplies, medications, transportation, laboratory reagents, test kits, and equipment. Existing biological and disease terminology was reused wherever possible. Numerical values, proportions, states, and statistical indicators were generally represented as attributes or research data rather than as independent Thing classes.

The Event category comprises nine direct subclasses: epidemic events, disease events, exposure events, investigation and surveillance events, biological sample collection events, laboratory testing events, prevention and control response events, diagnosis and treatment events, and environmental events. These classes represent identifiable processes and activities documented in research cases. Multiple event types may be associated with the same outbreak and linked to their corresponding temporal, spatial, and other contextual information.

The Relation category includes Transmission Relation as a specialised class for representing transmission-related assessments reported in research-case articles. Transmission-relation instances are linked, where supported by the source evidence, to relevant source and target entities, supporting evidence, assertion polarity, and certainty qualifiers. This representation preserves the evidential context and uncertainty of reported transmission assessments without treating inferred associations as confirmed transmission pathways. The detailed modelling approach is described in Section 2.4.

The ‘Research Elements’ category is used to represent the research activities and knowledge outputs recorded in source literature. Its scope encompasses not only research cases, research questions, research data, research methods, research models, model parameters, research tools, research results and research claims, but also information and evidence-based elements such as survey records, forms and research justifications. Research results include predictions, risk assessments, inference of infection sources, phylogenetic analyses, transmission chains and evaluations of prevention and control effectiveness; research claims include research findings, lessons learnt and research limitations, with the machine-readable organisation of research findings drawing on relevant methodological discussions.[37] With regard to standards and representation conventions, the conceptual definitions, attributes and relationship organisation of the aforementioned research element classes all draw upon the scientific knowledge modelling framework defined in IEEE Std 2807.4-2024 (ref. 38). For observational data, a representation method combining indicator names, indicator values and necessary statistical conditions is adopted, with reference to the observational semantics of SSN/SOSA.[32] The Chinese and English names, definitions and URIs for all concept categories are uniformly recorded in this ontology file and the data dictionary.

Regarding the specific representation of data and the modelling of relationships, for statistical information with spatiotemporal characteristics (such as the number of cases and vector indices), we used the research data entity to store the indicator names, values, units, and statistical criteria. Time and space conditions were then linked to their corresponding entities through relations such as “corresponds to time” and “corresponds to space,” thereby avoiding the direct modelling of numerical values as ordinary relationships between entities. To record transmission associations for which supporting evidence and certainty need to be recorded, we established a dedicated Transmission Relation class under the Relation category. In the overall organisation of semantic relationships, the ontology organises semantic relations into groups such as participation, transmission, association, composition, organisation, data, evidence, research, and content; among these, the transmission semantic group is used to connect instances of the Transmission Relation class with other relevant entities. Regarding modelling boundaries, when interpreting relationships causally, a distinction should be made among three types of judgements: co-occurrence, statistical correlation, and causation. This distinction is necessary to avoid drawing causal inferences based solely on co-occurrence. Relevant methodological discussions have also clarified this distinction.[39] Causal relationships were used only when there was clear evidence in the source text and it had been manually verified, to avoid directly interpreting general co-occurrence or correlation as causality; fine-grained differences that did not meet the criteria for creating new classes were represented through attributes or instance values, without further expanding the class hierarchy.

The structure of the ontology class hierarchy and the criteria for classifying each top-level class are presented in Table 2.

**Table 2: Overview of Ontology Levels.**

| Level 1 Category | Level 2 Category | Number of Class Nodes (Level 1/2/3/4) | Classification Dimensions or Modelling Criteria |
| --- | --- | --- | --- |
| Time | One-dimensional time domain, zero-dimensional time domain, periodic time | 1/3/2/0 (Total: 6) | Classified by Temporal Expression Forms |
| Space | Geographic regions, physical geographic features, human geographic entities, and vector breeding sites | 1/4/13/0 (Total: 18) | Classified by formation mechanism: naturally formed or artificially formed |
| Thing | Organisms, organisations, diseases, clinical manifestations, biological samples, prevention and control supplies, medications, modes of transportation, laboratory reagents and test kits, equipment for production and daily life | 1/10/10/6 (Total: 27) | Classified by Real-World Object Type |
| Event | Epidemic events, disease events, exposure events, investigation and surveillance events, biological sample collection events, laboratory testing events, prevention and control response events, diagnosis and treatment events, environmental events | 1/9/0/0 (Total: 10) | Classified according to the actual course of events or the nature of the activity; event types should not be conflated with characteristics such as state or mode. |
| Relation | Transmission Relation | 1/1/0/0 (Total: 2) | Classified by Relation Entity Type |
| Research Element | Research cases, research questions, research data, survey records and forms, research methods, research models, model parameters, research findings, research claims, research tools, research basis | 1/11/26/2 (Total: 40) | Classification Based on the Functional Roles of Research Elements in the Research Process |
| **Total** | — | 6/38/51/8 (Total: 103) | — |

## 2.3 Corpus Annotation

Semantic annotation and review were carried out by hand, with the original PDF as the annotation source and other text formats used solely to aid in reconstructing chapter, paragraph or table structures. The pipeline has five components: segmentation of title blocks and knowledge units, annotation of atomic triples for entities, attributes and relations, organisation of rule and transmission-related knowledge, ontology semantic mapping, and verification against source evidence. Rule and transmission-related knowledge was organised from the same annotation results, and source evidence was carried through the annotation and mapping phases and verified after the structured records were formed. Every structured record keeps its source information, namely the corresponding original text segment, page number or table cell, together with the original annotation line number. This ensures that each record can be traced back to the passage it was annotated from.

Existing research has explored methods for using domain ontologies to guide large language models in extracting knowledge from open domains.[40] In DRC-KG, machine assistance is deliberately restricted to flagging candidate content and running consistency checks, and every annotation is verified against the source article by an annotator before it enters the dataset; no record is released without source verification.

Firstly, heading blocks are divided based on the sections of the paper (such as the abstract, introduction, research subjects and methods, results, discussion and conclusions) to identify and organise the content of the original text. Subsequently, knowledge units are identified based on the meaning of sentences and their context, whilst retaining their respective sections and positions in the original text. The main text is annotated paragraph by paragraph and sentence by sentence in the order of the original text, covering structured survey facts, test results, data analysis, research findings and relevant explanations within the study. Where a knowledge unit contains multiple independent facts or parallel objects, it is split according to the principle of atomisation, ensuring that each ‘head entity–relation–tail entity’ triplet represents only a single semantic association. A single knowledge unit may correspond to multiple triples or attribute records. Quantities, proportions, durations, states and statistical indicators are represented as attributes of the corresponding entities, events or research data according to their semantic affiliation; no additional objects are constructed to form triples. The annotation of entities and relationships should correspond to the evidence in the source text. Where reference or omission is involved, verification should be carried out in the context to avoid adding facts that are not present in the source text. Where there are discrepancies in numerical values or conclusions at different points in the source text, the respective statements and sources should be retained; they should not be artificially merged or amended in the absence of supporting evidence.

Given that semi-structured content, such as tables, differs significantly in structure from the main text, this study annotates these two types of content separately and subsequently establishes links between them. Narrative annotations retained factual statements and research interpretations from each chapter; even when the same statistical information appeared in a table, the corresponding knowledge units in the main text were not omitted. Table annotation began by establishing a table-level index, identifying each table as “ART{paper number}-T{table number}” to preserve the table title, header hierarchy, row and column names, units of measurement, table notes, and original table structure information; second, cell-level structured records were created to preserve all cell values (including zero values and missing markers); merged cells retained both their original expressions and their decomposed structures; subsequently, by combining header and row/column conditions, normalised statistical records were formed that included statistical objects, indicators, values, denominators, units, and grouping conditions, and these were organised into table triples based on ontology semantics. Table data were stored in four separate sub-tables: the original table index, structured cells, normalised statistical records, and table triples with links. Knowledge units in the main text were linked to normalised statistical records through fields such as research cases, time, space, statistical subjects, and indicators; these link relationships were recorded in the table triples and link tables. In the tables of English-language papers, entity values, indicator names, grouping information, numerical values, and original evidence are retained in English; Chinese was used only for ontology mapping labels or explanatory notes. In total, 348 tables (150 Chinese, 198 English) were processed, yielding 52,786 semantic triples from tables.

When integrating data, we first determined whether the text and the tables described the same facts based on the statistical subjects, indicators, time, space, groupings, and statistical criteria. When the text used approximate figures and the table used exact values, we established a link only when the statistical subjects, criteria, and grouping conditions agreed, and we retained the original records and sources for each. For example, the text might say “approximately 16%” while the table gives “15.79%”. If the values differed substantially, we retained the original values and their respective statistical conditions separately; we did not compute arbitrary averages or overwrite either value, and we recorded the discrepancy as information requiring verification. The verification process included checking the coverage of the text’s information, the table’s structure and cell integrity, as well as the factual correspondence between the text and the table; the results of this verification were used to revise annotations, add links, or flag records as questionable.

In addition to the aforementioned annotation of general facts and statistical data, this study has established specific annotation guidelines for two distinct categories of knowledge: rules and transmission relationships. Firstly, the annotation of rule-based knowledge should be distinguished from that of general facts. Case definitions, diagnostic criteria, risk classification thresholds, intervention trigger conditions and statistical assessment criteria, amongst others, should only be recorded as rules when the source text simultaneously contains explicit conditions of applicability and requirements for judgement or intervention; whereas the number of cases, test results and measures actually taken should continue to be recorded as facts. Rules were organised according to a three-part structure consisting of “applicable subject,” “conditions,” and “judgement or intervention,” in that order. The “rule elements” and “rule content” fields are used to store the structural elements and the original text content of the rule, respectively. For multi-condition rules, we retained negative expressions, AND/OR logic, comparison symbols, interval boundaries, units, time windows, and source qualifiers such as “approximately” or “around”; alternative “or” conditions were not rewritten as conditions that had to be satisfied simultaneously. Threshold values and supporting explanations corresponded to the respective ontology attributes; when normative documents were involved, they were linked to the corresponding research basis.

The semantic characteristics of transmission-related knowledge vary with the research focus, analytical scale, and evidentiary structure of individual research cases. Within the curated corpus, Chinese-language studies predominantly address field epidemiological investigations of specific outbreaks, infection-source assessments, and prevention and control responses, whereas English-language studies additionally include research cases emphasising pathogen and vector investigations and spatiotemporal transmission patterns. Such heterogeneity in research content and evidentiary expression is reflected in the granularity, evidentiary context, and certainty expression of reported transmission-related statements, and motivates the recording approach described below.

Statements regarding transmission were recorded separately during the initial annotation phase, retaining qualifiers such as “possible,” “suspected,” “presumed,” “apparent,” and corresponding qualifying expressions from the original English text. Transmission statements were described primarily in terms of the nature of the transmission association and the certainty of the assertion: the nature of the transmission association indicates the type of statement, while the certainty of the assertion reflects the researcher’s degree of judgement and the certainty of the evidence; inferential statements were not directly interpreted as definitive facts of transmission. In the Chinese corpus, the nature of transmission associations is categorised into seven types according to the semantics of the original text: explicitly stated transmission associations; speculative or conditional transmission risks; general transmission mechanisms; transmission sources or importation associations; outbreak spread or affected scope; unknown transmission sources; and explicit statements that no transmission or spread has occurred. The English corpus retains the semantic characteristics and evidentiary boundaries of the transmission-related statements in the original text and does not forcibly adopt the same seven descriptive categories used for the Chinese corpus. For faithful recording, relative time expressions retained their original reference conditions; explicitly negative transmission judgements retained their negative phrasing; and cases where the source was unknown were distinguished from those where the source was not mentioned in the original text. In the transmission-related relation table, “instance roles” identify the functions of relevant objects; the attribute table records the original judgements and evidence characteristics; and the relation table uses “record roles” to distinguish between original assertions, object links, and evidence associations. Across tables, transmission-relation instance codes are used as technical association identifiers, and original annotations are traced via original line numbers and source information; these codes are used solely to record associations and do not replace original terminology or transmission judgements.

Although the classification criteria for the Chinese and English corpora differ, transmission-related knowledge in both languages is mapped to the same domain ontology, thereby providing a unified semantic framework for cross-linguistic representation and comparison. Consequently, the frequencies of raw categories across different languages cannot be directly compared; the seven categories mentioned above serve solely as annotation-level classifications for the Chinese corpus. Cross-linguistic integration and comparison are based on the results of semantic mappings derived from a shared ontology, rather than on a direct comparison of the raw category labels or the number of transmission-relation instances.

Within this framework, this study models transmission relations as a distinct, independently identifiable specialised class. This class is expressed through attributes and semantic relationships, specifically covering features of transmission links, transmission mechanisms, the direction of assertions, the certainty of assertions, and supporting evidence. Where evidence is present in the source text, this class associates the corresponding source and target of transmission. For statements involving general transmission mechanisms, risk factors or correlations that lack a clear source-target structure, this study retains them as relevant facts, attributes or research judgements based on their actual semantics, rather than forcibly modelling them as directed transmission relations. The complete modelling methodology is detailed in Section 2.4, whilst the consistency and correctness of cross-lingual ontology mapping have been evaluated in Section 5.3.

To ensure the uniform management and standardised representation of the various types of annotated knowledge described above, this study stores the initial annotation results in a single Excel workbook, which comprises three types of records: a main table of standard triples, a dedicated table of rules, and a dedicated table of transmission-related records. The general triple annotation master table records the research case, source file, title block, original text of the knowledge unit, as well as the head entity, relation, and tail entity; rule-based knowledge and transmission-related knowledge are recorded in their respective specialized tables. Correlations between the three types of initial records are established based on source files, research cases, knowledge units, and original annotation line numbers to preserve the original context and verification trail. Subsequently, semantic mapping of the initial annotated knowledge was performed based on the ontology. General triple knowledge and transmission-related knowledge are organised into class tables, attribute tables, and relation tables, respectively, and together with the rule summary table, they form a fixed seven-table structure: the three general-triple tables (class, attribute, and relation), the three transmission-related tables (class, attribute, and relation), and the rule summary table. The general relation table includes an “Ontology Relationship Type” field to record the standardised semantic relationship corresponding to the relationship expression in the source text, while retaining the original relation expression field. All class, attribute, and relation records maintain correspondence with the initial knowledge units through source file, research case, knowledge unit, and original line number. The original line number thus anchors every standardised representation to the evidence in the source text.

## 2.4 Representation of Uncertainty in Transmission Relationships

Transmission relationships are a key focus in tracing the origins of dengue outbreaks and analysing transmission processes; however, conclusions regarding sources of infection and transmission routes in research-case articles typically rely on indirect evidence. Incomplete case activity histories, asymptomatic or unreported infections, difficulties in ascertaining vector infection status, and limitations in laboratory and molecular epidemiological evidence can all influence assessments of transmission. Therefore, researchers typically need to integrate information such as the chronology of case onset, spatial distribution, exposure history, mosquito surveillance, and viral sequence analysis to form their conclusions. If relevant statements are simply converted into the generic three-part relationship consisting of “source,” “transmission to,” and “target,” in that order, the supporting evidence, conditions for judgement, and certainty qualifications in the original text are easily lost, and unconfirmed transmission hypotheses may be misinterpreted as established facts of transmission.

To preserve the distinction between reported transmission assessments and established pathways, we modelled Transmission Relation as a distinct class under the Relation category. A transmission-relation identifier links a reported assessment to its relevant entities, attributes, evidence, and available certainty, temporal, or spatial qualifiers. Where identified in the source article, transmission sources, targets, mechanisms, vectors, and relevant exposures are retained as associated information. An identifier does not, by itself, assert a complete source–target pathway or independently verified transmission. A directed source–target link was recorded only when the original article identified both endpoints and described a corresponding association. General transmission mechanisms, environmental risks, and statements without sufficient source–target information were retained in the appropriate factual, attribute, or research-judgement records without introducing unsupported directed links. Transmission mechanisms are represented using attributes or associated objects rather than subclasses of Transmission Relation.

To accurately characterise these transmission assessments, their semantics are recorded through a combination of transmission association characteristics, the certainty of assertions, and qualifiers in the original text. Transmission association characteristics describe the types of transmission knowledge under discussion, classified for the Chinese corpus into the seven categories described in Section 2.3. The certainty of assertions is classified into five qualitative levels based on the researchers’ terminology: explicit statements, strong inferences, possibilities or speculations, unconfirmed, and unknown; here, “unknown” refers to cases where the researchers’ level of confidence in the statement cannot be determined. Where available, the original qualifying terms are retained, including expressions such as “possible,” “suspected,” “speculative,” as well as “may,” “could,” “suggest,” and “plausible”; the certainty levels represent a qualitative categorisation of such terms and do not replace the original qualifying terms. The certainty level records how the original authors expressed their claim, in their own terms, and carries that expression into the structured record. This recorded certainty is not an independently verified probability that the reported transmission occurred. For statements denying transmission or those with unknown sources, their negative or unknown status is retained, and no instances of affirmative transmission relationships contrary to the original text are generated. To illustrate this modelling approach, Figure 3 presents two research-case examples, one from the Chinese-language corpus and one from the English-language corpus.

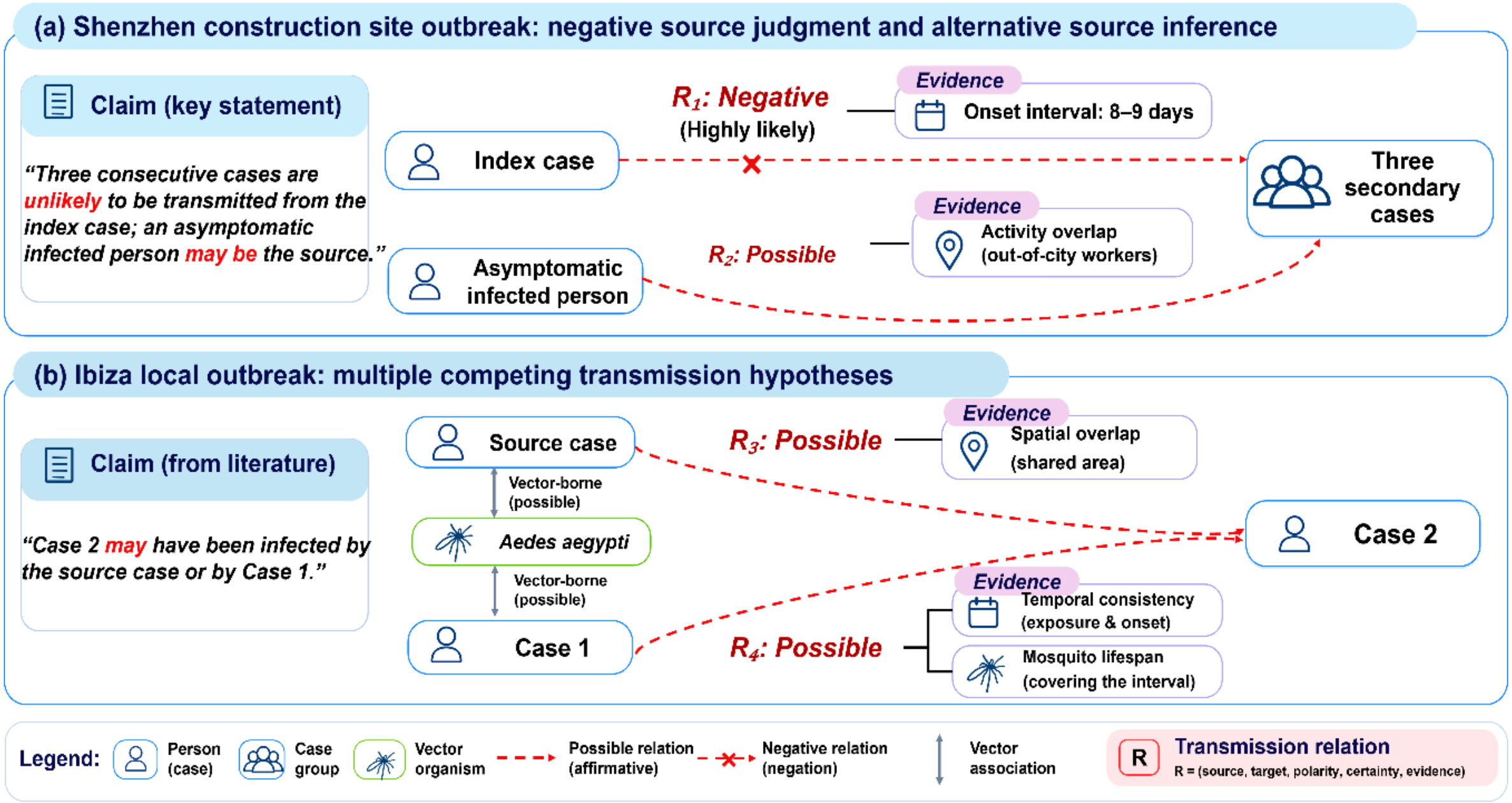

Figure 3: Representation of transmission uncertainty and supporting evidence in dengue research cases. Two case-based examples illustrate how DRC-KG represents reported transmission assessments while preserving their supporting evidence and uncertainty. (a) In a Shenzhen construction-site outbreak, the index case was considered an unlikely source of three subsequent cases, with an onset interval of 8–9 days supporting this negative assessment ($R_1$). An asymptomatic infected person was proposed as a possible alternative source, supported by overlapping activities among out-of-city workers ($R_2$). (b) In an Ibiza outbreak, two competing infection-source hypotheses were reported for Case 2: transmission from the source case ($R_3$) or from Case 1 ($R_4$). The supporting evidence includes spatial overlap, temporal consistency and mosquito lifespan. Aedes aegypti is shown as a potential vector in the illustrated transmission scenario. Red dashed arrows indicate possible transmission associations, red crosses indicate negative source assessments, purple-bordered boxes identify supporting evidence, and grey double-headed arrows indicate potential vector-related associations. $R_1$–$R_4$ denote distinct transmission-relation instances that preserve the corresponding assessments, available certainty qualifiers and supporting evidence without implying confirmed transmission pathways.

In the Chinese-language research-case article “Dengue Fever Outbreak at a Construction Site in Shenzhen (2019),” researchers conducted an on-site epidemiological investigation and concluded that “the three secondary cases were most likely not transmitted by the index case,” suggesting that “asymptomatic carriers from other cities who entered the construction site are the most likely point source.” As shown in Figure 3a, DRC-KG represents these two conclusions as candidate source associations with different assertion directions and levels of certainty.

For the candidate transmission relationship from the index case to three secondary cases ($R_1$), based on the statement in the original text that it is “highly unlikely,” the assertion polarity is recorded as negative, and the certainty is recorded as “Highly likely,” rather than as a confirmed absence of transmission. In this case, “the interval between onset of illness was only 8–9 days (equivalent to a single shortest external incubation period)” constitutes the temporal evidence supporting this negative judgement. For the candidate source association from an asymptomatic carrier to a cluster of secondary cases ($R_2$), based on the statement “highly probable,” it is represented as a possible alternative source hypothesis and linked to the supporting evidence that “the areas where workers from other cities were active overlapped with the workplace of the index case.” Because the proposed asymptomatic carriers had not been clearly identified, and the existing evidence is insufficient to confirm a specific source of infection, $R_2$ represents only an inferential source association at the outbreak level and does not constitute a confirmed transmission chain between cases. By retaining $R_1$ and $R_2$ separately, DRC-KG can simultaneously express both the negative judgement regarding the existing transmission pathway and the inference regarding an alternative source of infection, without simplifying either into a definitive transmission fact.

The English-language research-case article (“Detection of dengue in German tourists returning from Ibiza, Spain, related to an autochthonous outbreak, August to October 2022”) illustrates a scenario in which multiple candidate transmission routes coexist. As shown in Figure 3b, the researchers combined spatiotemporal information from field investigations with mosquito-borne transmission conditions to discuss the possibility that the virus was transmitted from the source case to Case 1 via Aedes aegypti; the mosquito-vector association shown in the figure illustrates this potential transmission mechanism. For Case 2, the researchers proposed two possible transmission pathways: one from the source case to Case 2 ($R_3$), and the other from Case 1 to Case 2 ($R_4$). $R_3$ primarily relates to evidence of spatial overlap between the areas where the index case was active and those where Case 2 was active; $R_4$ relates to supporting evidence such as the consistency between the timing of exposure and onset of illness, as well as the fact that the lifespan of mosquitoes spans the relevant time interval. Both relationships have been assessed in accordance with the likelihood judgements in the original text and recorded as ‘affirmative’ and ‘speculative-certain’ candidate transmission relationships, whilst retaining the corresponding qualifying statements from the original text. As the available evidence is insufficient to unambiguously determine the source of infection for Case 2, the DRC-KG retains $R_3$ and $R_4$ separately, rather than merging the two competing hypotheses into a single definitive transmission chain.

The two examples in Figure 3 demonstrate how DRC-KG preserves distinct transmission assessments and their supporting evidence without reducing them to confirmed transmission pathways. In the Shenzhen case (Figure 3a), $R_1$ represents a negative source attribution involving the index case, whereas $R_2$ records a possible alternative source involving an asymptomatic infected person. These assessments are retained separately, together with their respective temporal and exposure-related evidence. In the Ibiza case (Figure 3b), $R_3$ and $R_4$ represent two competing hypotheses concerning the infection source of Case 2, supported by spatial overlap and temporal or vector-related evidence. Potential mosquito-vector associations are represented separately from the candidate transmission relationships. By modelling each assessment as an identifiable transmission-relation instance with its reported source and target, assertion polarity, certainty qualifiers and supporting evidence where available, DRC-KG preserves the distinction between negative judgements, possible transmission associations and confirmed transmission facts. This evidence-traceable representation supports cross-case comparisons of transmission assessments, investigation of potential infection sources and subsequent evidence-constrained analyses of transmission relationships.

# 3 Data Records

The Dengue Research Case Knowledge Graph (DRC-KG) dataset described in this article is publicly available from Zenodo (version v1; https://doi.org/10.5281/zenodo.23902850).[41] The dataset comprises structured annotations from 261 published dengue research articles, including 138 Chinese-language articles indexed in the China National Knowledge Infrastructure (CNKI) and 123 English-language articles indexed in Web of Science (WoS). For data organisation, each article was treated as one research case, comprising the investigation findings, methods, analyses, and evidence reported within that article. A research case may address one or more dengue outbreaks, case clusters, or transmission processes; conversely, different articles may investigate the same outbreak. Accordingly, the 261 research cases do not represent 261 necessarily distinct outbreak events, and outbreak records were not merged across publications. The release comprises six resource groups: a research-case inventory, ontology-mapped annotation workbooks, ontology definitions, standardised tables and RDF representations, validation materials, and supporting code. Their contents and formats are described below.

The research-case inventory is provided as an Excel workbook (DRC-KG_261_Research_Papers.xlsx) and an equivalent UTF-8 CSV file. Each record identifies a publication by case_id, language (CN or EN), title, authors, journal, and publication_year. The inventory also provides row counts for the seven annotation worksheets (n_01–n_07), indicators of rule-based and transmission-related content, and derived counts of entities, attributes, relations, knowledge units, and evidence records. Case identifiers (CN-### and EN-###) encode the source-language subset and inventory order; they do not indicate outbreak chronology or epidemiological significance. Original article PDFs and third-party datasets are not redistributed. Source articles can instead be located using the bibliog raphic information provided in the inventory, subject to the publishers’ access conditions.

Ontology-mapped annotations are distributed in four Excel workbooks (.xlsx), with Chinese- and English-label versions provided for each source-language corpus. The paired versions represent the same annotation records and preserve the original source-language expressions; they differ in the language used for ontology labels and should not be counted as separate datasets. Each workbook contains seven worksheets: three for general triples (class, attribute, and relation records), one for consolidated rules, and three for transmission-related knowledge (class, attribute, and relation records). The general-triple worksheets record entity classifications, attributes and values, original relation expressions, and mapped ontology predicates. The transmission-related worksheets additionally provide transmission-relation identifiers, participant and record roles, assertion qualifiers, supporting evidence, and mapped relations. The rules worksheet records source-derived case definitions, thresholds, and decision or intervention conditions, together with their applicable subjects and supporting basis.

The DRC-KG ontology is distributed in RDF/XML (Dengue_Research_Case_Ontology.owl) and Turtle (Dengue_Research_Case_Ontology.ttl) serialisations, together with three ontology-definition workbooks: ontology_chinese.xlsx, ontology_english.xlsx, and ontology_bilingual.xlsx. These files document the class hierarchy, attribute definitions and domains, semantic relations, sources of ontology reuse or extension, and bilingual term mappings. The accompanying ontology_term_map.csv provides term identifiers, URIs, Chinese and English labels, aliases, definitions, and status information. It lists 467 distinct ontology terms: 103 classes, 210 attribute names, and 154 semantic relations. The ontology attribute worksheet contains 217 class-specific entries because some attributes are associated with more than one domain class; class-scoped identifiers distinguish these entries. The bilingual ontology workbook additionally documents attribute-category and relation-category labels, which are not included in the core terminology count. Project-defined ontology terms use the urn:dengekg:ontology: namespace. Table 3 presents selected ontology-definition fields; the accompanying data_dictionary.csv specifies the fields, data types, and value conventions of the standardised datasets. The ‘assertion certainty’ attribute is intended to record the degree of certainty expressed in the source literature, rather than this study’s independent probabilistic estimate of whether transmission occurred.

The machine-readable graph resources comprise 13 interlinked, standardised CSV files, a complete RDF serialisation file, an example graph, and processing scripts. These CSV files cover research cases (cases.csv), entities (entities.csv), attributes (attributes.csv), relations (relations.csv), transmission records (transmission.csv), transmission participants (transmission_participants.csv), transmission attributes (transmission_attributes.csv), rules (rules.csv), rule elements (rule_elements.csv), rule groups (rule_groups.csv), knowledge units (knowledge_units.csv), knowledge unit clusters (knowledge_unit_clusters.csv) and evidence references (evidence_references.csv). Field definitions and data types for the core fields of each table are given in data_dictionary.csv, whilst release_manifest.json records the dataset version, number of rows and file checksums. The RDF files comprise an instance vocabulary (instance_vocab.ttl), complete Turtle and N-Triples serialisation files (instances.ttl and instances.nt), sample graphs in Turtle and JSON-LD formats (graph_sample.ttl and graph_sample.jsonld), and a graph build manifest (graph_build_manifest.json).Instance identifiers use the urn:dengekg:instance: namespace, and graph-specific terms use urn:dengekg:graph:. The released RDF graph contains 5,082,372 triples and is provided in complete Turtle and N-Triples serialisations. A separate internal validation graph, comprising 2,735,408 triples, was generated from the same annotation records using a different instantiation and provenance representation. The internal graph retains additional source-evidence information and was used for structural consistency validation. The two triple counts therefore refer to different graph representations and should not be treated as interchangeable. The accompanying scripts generate the standardised tables and RDF representations from the source annotation workbooks without introducing additional manually asserted facts.

**Table 3: Selected core fields in the ontology definition workbook.**

| Field | Type | Definition | Value domain / missing-value rules | Example |
| --- | --- | --- | --- | --- |
| Primary class (class sheet) | Enumerated | Top-level ontology category organising all class nodes | Six values: Time, Space, Thing, Event, Relation, and Research Element. Required in the first row of a group; subsequent rows in the group are blank. | Event |
| Secondary class (class sheet) | Enumerated | Direct subclass of a primary class | 38 values (see ontology file); blank cells inherit the preceding value at the same classification level. | Outbreak event |
| Tertiary class (class sheet) | Enumerated | Subclass of a secondary class | 51 values; optional if no further subdivision is defined. | Water system |
| Quaternary class (class sheet) | Enumerated | Subclass of a tertiary class at the deepest hierarchy level | Eight values: dengue virus serotypes 1–4; Aedes aegypti; Aedes albopictus; natural environmental data; and social environmental data. Otherwise blank. | Aedes albopictus |
| Classification basis (class and attribute sheets) | Text | Criteria and conventions underlying the subdivision of a class or attribute | Free text; each rule is entered in the first relevant row at the same hierarchical level only. | Classified by temporal expression |
| Inheritance/extension source (all three ontology sheets) | Text | Source of ontology reuse or project-specific extension | Named external resources (including BFO, OWL-Time, GeoSPARQL, IDO, IDODEN, OBI, PROV-O, NCBITaxon, SEPIO, GeoNames and GB/T 13923-2022), other sources, or project extension; optional. | Direct reuse of BFO_0000202 |
| Domain class (attribute sheet) | Class reference (enumerated) | Ontology class to which the attribute applies (its domain) | 54 ontology classes eligible to bear attributes; required. | Outbreak event |
| Attribute category (attribute sheet) | Enumerated | Semantic grouping of attributes | 21 controlled values, including basic attributes, status, demographic attributes, testing time, and source-evidence attributes; required. | Status |
| Primary attribute (attribute sheet) | Text | Attribute name that, together with its domain class, identifies a specific attribute | 210 attribute names; unique in combination with the domain class; required. | Progression status |
| Secondary attribute (attribute sheet) | Text | Further subdivision of a primary attribute | Three values: number of strains used for sequence alignment, incubation period duration, and number of whole-genome sequences; mostly blank. | Incubation period duration |
| Value range or target (attribute sheet) | Text | Value type, permissible range, or target of an attribute | 124 expressions, including dates/times, numerical values and units, text/enumerations, qualitative source descriptions, and ontology class names; required. | Under investigation / response underway / controlled / ended |
| Definition note (attribute sheet) | Text | Meaning and usage of an attribute | Free text; nonempty for all 217 entries; required. | Describes outbreak progression at a particular time point. |
| Unified classification and value boundary (attribute sheet) | Text | Manually reviewed rules for attribute consolidation and value boundaries | Free text; nonempty for all 217 entries; required. | Assign only if the entity being modified matches the domain class. |
| Semantic relation (semantic relation sheet) | Enumerated | Predicate expressing a semantic association between subject and object | 154 globally unique predicates; required. | Occurs in time (occursInTime) |
| Subject class (semantic relation sheet) | Class reference (multivalued) | Domain of a semantic relation | One or more ontology classes, separated by the Chinese enumeration delimiter in the source file; required. | Event |
| Object class (semantic relation sheet) | Class reference (multivalued) | Range of a semantic relation | One or more ontology classes, separated by the Chinese enumeration delimiter in the source file; required. | Time |
| Relation category (semantic relation sheet) | Enumerated | Semantic grouping of relations | 69 controlled values, including temporal, spatial, participation, data, evidence, and research relations; required. | Temporal relation |
| Relation definition (semantic relation sheet) | Text | Semantic definition and intended scope of a relation | Free text; required. | Indicates the time associated with the occurrence or duration of an event. |
| Source-expression and reasoning constraint (semantic relation sheet) | Text | Constraints to be respected in mapping source expressions and reasoning | Free text; required. | The subject must be an event; the publication year must not be mistaken for the time of outbreak occurrence. |

CSV field names use lowercase English with underscores. Cross-table references use case_id, entity_id, attribute_id, relation_id, transmission_id, rule_id, rule_element_id, ku_id, and evidence_id, as applicable. Provenance is maintained through source_sheet and source_row (or first_source_row for entity records) in row-level tables. Aggregated records keep locators to the rows that contribute to them: knowledge_units.csv provides source_sheets and source_rows, rules.csv provides source_rows, and cases.csv lists the contributing source_files. A knowledge unit is a contextually interpretable passage from a source article. Rather than reproducing the passage in the standardised knowledge_units.csv file, the release provides a SHA-256 hash of its normalised text (text_sha256), text length (text_length), and worksheet-row locators (text_mode = locator_only). Original wording is retained in the annotation workbooks, enabling source-based interpretation and verification. Further field descriptions and missing-value conventions are given in data_dictionary.csv.

Transmission-relation identifiers (e.g., TR-CN-001-001) connect class, attribute, and relation rows associated with the same source-reported transmission-related assessment. Participant and instance roles indicate the functions of the associated entities, whereas record roles distinguish source assertions, participant links, and evidence associations. Where available, assertion polarity, certainty, and transmission association nature preserve distinctions among reported source–target assessments, tentative risks, and unresolved infection sources. The graph_ready field indicates whether the required participant information is available for structural graph representation; it does not signify epidemiological confirmation of a transmission pathway. Source–target links are not introduced where the reported evidence does not support the corresponding association. Entity records include an identity_status field for candidate identity resolution, without automatically merging outbreak events across publications. Travel histories, sequence similarity, spatial proximity, and other contextual observations are retained as evidence associated with the relevant reported assessments.

The 05_validation/ directory contains materials for the four dimensions of Technical Validation: completeness (4.1_completeness/), reliability (4.2_reliability/), consistency (4.3_consistency/), and usability (4.4_usability/). These include source-based reference facts and Fact Recall calculations; independent annotation and disagreement-review workbooks, agreement-analysis scripts, and a stratified sample of 1,000 manually verified assertions; SHACL validation specifications and reports, cross-sheet checks, and cross-language mapping records; and 12 competency-question categories with 40 test instances, SPARQL queries (.rq), returned results, and reference-answer comparisons. The 06_code/ directory provides web-interface code and a static HTML/JavaScript interface with case-level JSON data. Together, the data documentation, validation records, and accompanying scripts support inspection and reproduction of the released resource, subject to the specified data and software licences.

# 4 Data Overview

Across the Chinese- and English-language corpora, the seven ontology-mapped worksheet categories contain 213,851 annotation rows: 89,020 class, 65,474 attribute and 52,790 relation rows for general triples; 1,776 class, 2,237 attribute and 1,606 relation rows for transmission-related knowledge; and 948 rows in the consolidated rules worksheet. The row counts shown in Table 4 represent one ontology-label version per corpus, avoiding double-counting the parallel Chinese- and English-label workbooks. Each row counts one annotation entry; the corresponding distinct objects are 625 transmission-related instance identifiers (563 from Chinese-language articles and 62 from English-language articles) and 250 distinct rules, and the released RDF graph contains 5,082,372 triples. The distribution of transmission-related instance identifiers across the two language subsets should be interpreted in the context of differences in study focus, reporting granularity, and source-level annotation conventions between the Chinese- and English-language corpora (Section 2.3). These identifiers organise transmission-related assessments and their supporting evidence rather than necessarily representing complete or confirmed transmission pathways; their raw counts are therefore not directly comparable as measures of transmission frequency. Table 5 summarises corpus coverage and selected data categories.

A total of 625 transmission-related instance identifiers were established to connect reported transmission assessments with their associated entities, semantic qualifiers, and supporting evidence across the structured worksheets. The representation of individual instances varies according to the nature and completeness of the evidence available in the source studies. Directed source–target associations were established where supported by the original literature, whereas statements involving transmission risks, inferred infection sources, or indirect epidemiological evidence were retained through appropriate factual, attribute, and evidence records without introducing unsupported transmission pathways. Accordingly, the number of transmission-related identifiers reflects the scope of traceable transmission-related knowledge represented in DRC-KG rather than the number of complete or confirmed transmission pathways.

**Table 4: Annotation record counts across the seven ontology-mapped worksheets by source language.**

| Worksheet | Chinese (rows) | English (rows) | Total (rows) |
| --- | --- | --- | --- |
| 01 General triples: classes | 48,590 | 40,430 | 89,020 |
| 02 General triples: attributes | 25,692 | 39,782 | 65,474 |
| 03 General triples: relations | 32,785 | 20,005 | 52,790 |
| 04 Consolidated rules | 119 | 829 | 948 |
| 05 Transmission relations: classes | 1,628 | 148 | 1,776 |
| 06 Transmission relations: attributes | 1,956 | 281 | 2,237 |
| 07 Transmission relations: relations | 1,505 | 101 | 1,606 |
| Total | 112,275 | 101,576 | 213,851 |

**Table 5: Summary statistics for the DRC-KG dataset.**

| Metric | Value |
| --- | --- |
| Included research cases | 261 (138 Chinese; 123 English) |
| Countries/regions covered | 45 (China and 44 other countries/regions) |
| Outbreak occurrence years | 1963–2025 (Chinese: 1978–2025; English: 1963–2024) |
| Structured tables | 348 (150 Chinese; 198 English) |
| Table-derived semantic triples | 52,786 |
| Outbreak events | 2,966 (1,951 Chinese; 1,015 English) |
| Transmission-related instance identifiers | 625 (563 Chinese; 62 English) |
| Rules | 250 (27 Chinese; 223 English) |

# 5 Technical Validation

The technical validation of DRC-KG encompassed four dimensions: completeness, reliability, consistency, and usability. Together, these dimensions were used to systematically assess the coverage of facts reported in the source research articles, the reliability of structured knowledge, semantic and structural consistency, and the capacity of the knowledge graph to support queries and answers to research questions.

The completeness evaluation was conducted using a manually curated reference fact set compiled from a sample of 30 research papers (15 in Chinese and 15 in English). This study introduced the Fact Recall (FR) metric to measure the extent to which the structured annotations cover the factual information in the original texts.

Two complementary methods were employed for reliability assessment. Firstly, inter-annotator agreement (IAA) was used to evaluate the consistency of annotators’ judgements regarding entity categories, attribute assignments, relationship semantics and transmission-related judgements; this metric was expressed in terms of the raw agreement rate and Cohen’s $\kappa$ coefficient. Secondly, manual verification was carried out on 1,000 stratified samples of structured knowledge records, comparing each entry against the source text to estimate fact-level precision and assess factual accuracy.

The consistency assessment covers four aspects: ontology terminology and semantic mapping, cross-lingual semantic alignment, cross-table link integrity, and RDF structural constraints. Firstly, the alignment between annotated records and the shared-domain ontology is assessed through ontology terminology and semantic mapping checks. Secondly, cross-lingual semantic mapping verification is conducted for bilingual knowledge representations derived from 138 Chinese and 123 English papers. This evaluation combines automated checks of bidirectional correspondences between Chinese and English ontology labels with manual verification of 600 hierarchically sampled annotated records and 100 pairs of cross-lingual expressions, aiming to verify the correctness of their mapping to the shared ontology. Any issues identified during manual verification have been corrected with reference to evidence from the original texts. Furthermore, the study verified the integrity of cross-table links by checking Transmission Relation (TR) instance identifiers, and validated RDF instances against SHACL constraints to assess their structural consistency.

Usability was assessed using 40 test instances. These instances were developed based on 12 categories of competency questions (CQs), covering topics such as pandemic characteristics, case information, spatio-temporal associations, sources of transmission, transmission uncertainty, types of evidence, prevention and control measures, and epidemiological statistics. To assess the contribution of semantic qualifiers and evidence-related information to the performance of knowledge graph queries, this study conducted comparative experiments on two semantic representations derived from the same case data. These two representations were, respectively, a complete representation containing evidence information and a representation simplified to subject-predicate-object (SPO) form. Both were evaluated using the same capability questions and reference answers. The evaluation process involved using SPARQL queries to test the strength of evidence supporting the data, and manually cross-checking the returned answers against the original text to compare the ability of the two representations to answer the research questions.

Table 6 provides a comprehensive overview of these four assessment dimensions, listing for each dimension the subjects and methods of assessment, the main conclusions and scope of interpretation, and specifying the denominators on which the reported ratios are based.

**Table 6: Evaluation design and principal results of DRC-KG technical validation.**

| Dimension | Evaluation objects and methods | Main findings | Scope of interpretation |
| --- | --- | --- | --- |
| Completeness | Source-based verification of 30 sampled PDF articles (15 Chinese and 15 English). A reference set of facts was compiled from the source articles, and Fact Recall (FR) was used to assess coverage by the structured annotations. | Reference facts: 3,709; true positives (TP): 3,483; false negatives (FN): 226; overall FR: 93.91% (Chinese: 93.19%; English: 94.39%). | Assesses the coverage of facts reported in dengue research cases by the structured representation of DRC-KG. |
| Reliability | Two complementary evaluations were conducted. For inter-annotator agreement (IAA), stratified annotation samples from Chinese and English cases were independently evaluated by two annotators, using observed agreement and Cohen’s $\kappa$. For fact-level precision, 1,000 structured knowledge assertions were sampled by stratum (300 entity classifications, 300 attribute facts, and 400 relation facts) and manually checked against the source articles. | IAA: overall observed agreement, 82.8%; Cohen’s $\kappa = 0.823$; entity classification, 85.0%; attribute assignment, 80.0%; relation semantics and direction, 78.0%; transmission evidence category, 78.7%; certainty judgement, 90.5%. Fact-level precision: 902/1,000 correct (90.20%); stratified weighted precision, 90.16% (approximate 95% CI: 88.17%–92.14%). | Assesses reliability from two complementary perspectives: agreement between annotators and factual accuracy of structured assertions relative to the source articles. |
| Consistency | Ontology terminology and semantic mapping checks; automated assessment of bidirectional Chinese–English ontology label correspondence; manual semantic validation of 600 stratified sampled annotation records and pairwise mapping validation of 100 cross-language expression pairs; TR-identifier-based cross-sheet linkage checks; and SHACL validation of RDF instances. | Terminological matching and previously evaluated semantic mappings: 100%; 448 unique bilingual ontology label pairs with no detected bidirectional mapping conflicts; 577/600 records passed semantic validation (96.17%; Wilson 95% CI: 94.31%–97.43%); 96/100 pairs passed bilateral mapping validation (96.00%; Wilson 95% CI: 90.16%–98.43%). The 23 record-level and four pair-level issues identified in manual review were corrected. Cross-sheet checks found 49 TR identifiers (40 Chinese, 9 English) lacking at least one of their three row types, 23 lacking an attribute row and 26 a relation row, all consistent with the omission of unsupported directed source–target links and no identifier spanning more than one research case; zero SHACL violations in the internal validation graph (2,735,408 triples; predefined SHACL shapes with RDFS inference). | Assesses bilingual ontology label consistency, the correctness of mapping source-language expressions to shared ontology concepts, the validity of both mappings in cross-language pairs, cross-sheet linkage integrity, and conformance of RDF data to structural constraints. |
| Usability | Forty test instances were developed from 12 categories of competency questions. Source-linked SPARQL queries were executed for evidence-aware and simplified SPO representations, and returned answers were manually reviewed against the original articles. | Schema support: 12/12 CQ categories; predefined structured fields retrievable for 40/40 instances in the evidence-aware representation. Reviewed answers passed: evidence-aware representation, 37/40 (92.5%); simplified SPO representation, 16/40 (40.0%); difference, 52.5 percentage points. | Assesses support for predefined research questions and compares the contribution of semantic qualifiers, transmission uncertainty, and evidence information to answer completeness and correctness. |

## 5.1 Completeness

Completeness was assessed in terms of corpus coverage and the retention of knowledge from source articles. With respect to corpus coverage, DRC-KG contains 261 research cases derived from 138 Chinese-language and 123 English-language articles, covering 45 countries and regions and dengue outbreaks occurring between 1963 and 2025 (Table 5). The research topics included field epidemiological investigations, case and exposure analyses, aetiological and vector studies, spatio-temporal transmission analyses, and prevention and control measures. The extent to which knowledge was retained was assessed against a manually verified set of factual references, with the aim of examining the coverage and representation of factual content from the original text in the structured annotations (Table 6).

To assess the retention of factual information in the source texts, this study employed purposive sampling to select 30 case study papers (15 in Chinese and 15 in English) covering a range of research topics. The study collated the facts reported in the main text and tables of the papers and conducted manual verification against the original PDF files to construct a manual reference fact set. Subsequently, each reference fact was matched with the corresponding structured annotation in DRC-KG. The evaluation dimensions covered the association between cases and events, attribute attribution, numerical values and grouping conditions, temporal roles, conditional rules, negative judgements, and uncertainty qualifiers in transmission assessments. The matching process employed a binary criterion: facts with a corresponding structured representation were classified as true positives (TP), whilst those lacking a structured representation were classified as false negatives (FN). By verifying the reference facts, merging duplicates, and performing item-level matching, a unified completeness assessment result was ultimately derived.

This study employs Fact Recall (FR) to quantify the extent to which DRC-KG covers the factual information in the source text; the calculation method is shown in Equation (1):

$$\mathrm{FR} = \frac{\mathrm{TP}}{\mathrm{TP} + \mathrm{FN}} \times 100\% \tag{1}$$

Following fact verification and deduplication, the final evaluation set comprised 3,709 valid reference facts. Of these, 3,483 matched the corresponding structured representations in DRC-KG and were classified as true positives (TP); 226 did not match and were classified as false negatives (FN), resulting in an overall fact recall rate of 93.91 per cent. The fact recall rate for Chinese research cases was 93.19 per cent (1,395/1,497), whilst that for English research cases was 94.39 per cent (2,088/2,212). The above results demonstrate that DRC-KG is capable of effectively capturing and preserving factual information from dengue fever research cases in a structured semantic form, thereby providing a data foundation for knowledge retrieval, relationship analysis and cross-case integration.

Among the 3,709 reference facts, 226 did not have a corresponding structured representation under the predefined binary matching criterion, comprising 102 facts from Chinese-language articles and 124 from English-language articles. These unmatched facts indicate residual gaps in factual coverage within the evaluated sample; they should be distinguished from incorrect representations of facts already recorded in DRC-KG. Because the reference set was derived from 30 purposively selected research-case articles, the reported Fact Recall describes coverage in this sample rather than an exhaustive assessment of all facts in the 261-article corpus.

To organise tabular knowledge, this study processed 348 tables from the source texts (150 in Chinese and 198 in English), generating 52,786 semantic triples derived from the tables. The table annotations retained the names of indicators, grouping criteria, units of measurement, denominators, and the original row-and-column context. This establishes traceable links between the structured knowledge and the original tables, and supports source-based retrieval, data validation and cross-case analysis.

## 5.2 Reliability

In DRC-KG, the reliability of structured knowledge is determined by a combination of manual verification against the source text, Inter-Annotator Agreement (IAA) evaluation, and fact-level precision assessment. In particular, manual verification focuses on key semantic information across five dimensions, including entity reference and category affiliation; the association of attributes with entities or events; numerical values and units; subject and object roles and the direction of relationships; and temporal scope, negation and expressions of uncertainty. For English-language research papers, entity values, indicator names and evidence from the source text are retained in their original English form. Ontology mapping labels are used solely to support consistent semantic classification, whilst maintaining the correspondence between the structured representation and the source text.

Inter-rater reliability was assessed on 1,311 items stratified from Chinese and English research case studies, yielding 1,422 categorical judgements across five dimensions; 100 boundary cases were evaluated separately and excluded from $\kappa$ calculation. Two raters independently annotated the dataset following standardized guidelines, covering entity types, attribute assignments, relationship semantics and directionality, transmission claim categories, and certainty judgements. Agreement for predefined categories was evaluated using raw percentage agreement and Cohen’s $\kappa$, while span-boundary discrepancies were adjudicated using standardized boundary-matching rules. Across all 1,422 judgements, overall agreement reached 82.8% (Cohen’s $\kappa = 0.823$). Category-specific agreement was 85.0% for entity types, 80.0% for attribute assignments, 78.0% for relationship semantics and directionality, and 90.5% for transmission certainty. Among the 211 transmission statements, exact match on the seven-class evidence sets reached 78.7%. Discrepancies primarily stemmed from relation directionality/synonymy, entity boundary delineation, metric-versus-unit confusion, and evidence over- or under-tagging. Senior coordinators resolved conflicts against source texts and the domain ontology; persistent ambiguities were retained and tagged as ‘unresolved’.

To evaluate factual-level accuracy, this study randomly sampled 1,000 records (500 in each language) from the structured annotations in Chinese and English, comprising 300 entity classifications, 300 attribute facts and 400 relationship facts. For each structured record, entity categories, attribute attributions, relationship semantics and direction, numerical information and key qualifiers were verified against the original research papers, and binary correctness judgements were made based on consistency with the original text and semantic coherence. Manual verification identified a total of 902 correct records and 98 incorrect records, resulting in a sample accuracy rate of 90.20 per cent. After weighting the six sampling strata based on the representativeness of each stratum within the candidate data population, the population accuracy rate at the fact level was 90.16 per cent, with an approximate 95 per cent confidence interval of 88.17 per cent–92.14 per cent.

In the Chinese corpus, the precision rates for entity categories, attribute facts and relationship facts were 84.00 per cent, 94.67 per cent and 92.50 per cent respectively; in the English corpus, the precision rates for these three categories were 90.00 per cent, 95.33 per cent and 85.50 per cent respectively. Attribute facts are the category with the most consistent precision rates, exceeding 94.67 per cent in both corpora and even reaching 95.33 per cent in the English corpus. For the remaining categories, there are differences in performance between the two corpora: relationship facts have a higher precision rate in the Chinese subset (92.50 per cent), whilst entity categories have a higher precision rate in the English subset (90.00 per cent). All six of the above estimates fall within the range of 84.00 per cent to 95.33 per cent.

The fact-level precision assessment complements the source-based Fact Recall evaluation by assessing a distinct dimension of data quality. Fact Recall evaluates whether reference facts reported in the source publications have corresponding representations in DRC-KG, whereas fact-level precision evaluates the correctness of existing structured annotations against the original papers. The 98 incorrect records identified among the 1,000 sampled annotations thus describe errors in represented assertions rather than omitted reference facts.

## 5.3 Consistency

Consistency evaluation assessed ontology-based semantic mapping, cross-language knowledge representation, cross-sheet linkages, and RDF structural constraints while preserving legitimate differences in the findings reported by individual studies. Differences in case definitions, investigation scope, and available evidence may lead studies of similar outbreaks to reach different conclusions regarding infection sources. DRC-KG therefore uses a shared ontology to represent these findings together with their supporting evidence and uncertainty qualifiers, rather than merging distinct assessments into a single definitive conclusion.

The DRC-KG ontology comprises a total of 103 hierarchical class nodes, 217 attribute definitions, and 154 semantic relationships. Within the established evaluation scope of the ontology, both the ontology label name matching coverage and the semantic mapping compliance rate for the terms under examination reached 100 per cent. Furthermore, this study conducted an automated check for bilingual consistency across the expressions found in 138 Chinese research cases and 123 English research cases. This check covered a total of 329,564 label correspondences, involving 448 independent pairs of Chinese and English ontology labels, and no bidirectional mapping conflicts were detected.

Subsequently, this study evaluated cross-lingual semantic mapping through manual verification. A sample of 600 annotated records was extracted, stratified by language and annotation type, comprising 300 records for each language and 200 records each for entity categories, attributes and semantic relations. Verifiers assessed the mapping relationships based on the original knowledge units, context, source text and ontology definitions. For expressions involving reference, ellipsis or abbreviations, judgements were made based on contextual evidence rather than relying solely on exact string matching. Overall, 577 of the 600 records passed verification (96.17 per cent; Wilson’s 95 per cent confidence interval ranges from 94.31 per cent to 97.43 per cent), with a pass rate of 97.00 per cent for Chinese records and 95.33 per cent for English records. In addition, 100 Chinese–English expression pairs were reviewed to determine whether each expression was correctly mapped to the shared ontology, without requiring the specific entities or facts described in different studies to be identical. Of these, 96 pairs passed bilateral mapping validation (96.00%; Wilson 95% CI, 90.16%–98.43%). Results appear in Table 7 (records) and Table 8 (pairs). The review identified 23 problematic annotation records and four problematic expression pairs, which were subsequently corrected using the source texts and ontology definitions.

RDF structural consistency was evaluated using an internal validation graph generated from the complete annotation dataset. The graph comprised 2,735,408 RDF triples represented in accordance with the RDF 1.1 specification[42] and retained additional source-evidence information for validation. Predefined SHACL shapes[43] were applied using pySHACL with RDFS inference to assess source references, required structural links, field types, and numerical formats. No violations were detected under the configured constraints. The reported SHACL results therefore refer to the internal validation graph, which is distinct from the RDF graph distributed with the dataset.

Transmission-relation (TR) identifiers link class, attribute, and relation records describing infection sources, transmission targets, supporting evidence, and assertion qualifiers. The Chinese and English corpora contain 563 and 62 TR identifiers, respectively, of which 539 and 60 occur in the corresponding transmission-related relation tables. Item-level inspection of all 625 identifiers found that 49 (40 Chinese, 9 English) lack at least one of their three row types: 23 lack an attribute row and 26 lack a relation row, whereas every identifier has a class row. No identifier spans more than one research case. These absences are consistent with the annotation rule that a directed source–target link is recorded only where the source study supports the association, and that qualifier attributes are recorded only where the source reports them.

**Table 7: Results of manual cross-language semantic mapping validation.**

| Validation category | Chinese corpus | English corpus | Overall |
| --- | --- | --- | --- |
| Entity class mapping | 98/100 (98.00%) | 98/100 (98.00%) | 196/200 (98.00%) |
| Attribute mapping | 97/100 (97.00%) | 98/100 (98.00%) | 195/200 (97.50%) |
| Semantic relation mapping | 96/100 (96.00%) | 90/100 (90.00%) | 186/200 (93.00%) |
| Record-level semantic mapping validation | 291/300 (97.00%) | 286/300 (95.33%) | 577/600 (96.17%) |

**Table 8: Results of cross-language expression-pair mapping validation.**

| Validation category | Pairs passed | Pairs reviewed | Pass rate |
| --- | --- | --- | --- |
| Entity class | 39 | 40 | 97.50% |
| Attribute | 29 | 30 | 96.67% |
| Semantic relation | 28 | 30 | 93.33% |
| Overall | 96 | 100 | 96.00% |

## 5.4 Usability

A competency-question (CQ)-based approach to ontology evaluation was used to assess the query usability of DRC-KG.[44] Twelve competency-question categories (CQ01–CQ12) were defined to cover outbreak events and their temporal relations, cases and exposures, pathogen and vector testing, tabular statistics, decision rules, transmission assessments, and source-evidence tracing (Table 9). Based on these categories, 40 test instances were constructed from research facts explicitly documented in Chinese- and English-language dengue case studies. The instances covered different types of research questions, with particular emphasis on infection-source assessments, transmission uncertainty, evidence provenance, and statistical contexts that require multiple semantic elements to be interpreted together.

Each test instance specifies the target case study, the entity attributes or relationship paths to be retrieved, and the reference answer determined based on the original text. The construction and interpretation of queries require attention to three levels. Firstly, distinguishing between different temporal roles, such as the onset of symptoms, the time of case reporting, and the timing of laboratory testing. Secondly, reconstructing the statistical context within tabular records. Finally, a distinction must be made between transmission relationships with clear source-to-target links and epidemiological evidence that provides only indirect clues. Furthermore, the query process simultaneously retrieves relevant statements from the source text. For queries returning empty results, these must be assessed against the reference answer; if the empty result corresponds to the actual situation described in the source text, the test is deemed to have passed.

To assess the contribution of semantic qualifiers and evidential information to query performance, this study constructed two semantic representations based on the same set of case study data. The first is an ‘evidence-aware’ representation, which retains event attributes, transmission relations, certainty qualifiers, evidence categories, and source information. The second is a simplified subject-predicate-object (SPO) representation, which retains only core relational facts. Both representations were evaluated using the same set of 40 test instances and reference answers derived from the original text. Following the execution of SPARQL queries against each representation, the returned answers were verified manually according to a standardised set of criteria.

This evaluation covers three aspects: ontology schema support, data retrieval capability, and answer accuracy. The schema support assessment evaluates whether the ontology contains the classes, properties, and relationships required to express the target question. The data retrieval capability assessment evaluates whether relevant structured facts can be effectively retrieved. Answer accuracy is determined by comparing the returned results with the reference answers derived from the original text. The test is only deemed to have passed if the returned answer correctly reflects the core facts, the direction of relationships and the basic semantic qualifiers, and is consistent with the evidence in the original text. If there are factual errors, omissions of key information or unsubstantiated claims, the test is deemed to have failed. Depending on the specific question, key qualifiers include temporal roles, negative judgements, certainty of transmission, evidence categories, and grouping conditions. The above method not only verifies whether relevant facts can be retrieved, but also assesses whether the query can accurately answer research questions involving complex semantic requirements.

**Table 9: Twelve competency-question categories for DRC-KG and their evaluation objectives.**

| ID | Competency question (summary) | Evaluation focus |
| --- | --- | --- |
| CQ01 | Retrieve outbreak, disease, exposure, investigation and surveillance, biological specimen collection, laboratory testing, and prevention and control events in a research case, together with their associated temporal information. | Event classification and temporal relations |
| CQ02 | Distinguish dates of symptom onset, case reporting, confirmation, specimen collection, and laboratory testing. | Temporal-role differentiation and event attribution |
| CQ03 | Retrieve cases, pathogens, vectors, and geographical locations associated with an outbreak. | Entity–event associations |
| CQ04 | Identify cases with travel or exposure histories and retrieve the original statements supporting those records. | Distinguishing exposure records from transmission facts |
| CQ05 | Retrieve research cases reporting infection-source assessments qualified by terms such as “possible” or “suspected”. | Inferential claims and certainty qualifiers |
| CQ06 | Retrieve transmission-related records with identifiable sources, targets, and supporting evidence. | Criteria for source–target transmission relations |
| CQ07 | Identify viral-sequence or spatiotemporal clues that are insufficient to establish a specific transmission chain. | Avoiding overinterpretation of transmission relations |
| CQ08 | Retrieve the original source text, research case, and evidence category associated with a transmission assessment. | Evidence categorisation and provenance tracing |
| CQ09 | Filter research cases by control measures and the times at which they were implemented. | Intervention–time associations |
| CQ10 | Reconstruct statistical groups, indicators, numerical values, units, and denominators from publication tables. | Complete context of tabular statistics |
| CQ11 | Retrieve case definitions, vector-surveillance thresholds, and other decision or response rules. | Distinguishing decision rules from observed facts |
| CQ12 | Retrieve semantically equivalent concepts across Chinese- and English-language publications without incorrectly merging outbreak events from distinct research cases. | Cross-language ontology alignment and event-identity boundaries |

Across the 40 test instances, all 12 competency-question categories were supported by the ontology schema, and the evidence-aware representation retrieved the predefined structured fields for all 40 instances. According to the source articles and the manual review, the evidence-aware representation passed 37 of 40 tests (92.5%), whereas the simplified SPO representation passed 16 of 40 tests (40.0%). The difference in answer pass rates was 52.5 percentage points under the same test instances, reference answers, and review criteria.

The comparison showed that the evidence-aware representation performed better on complex questions requiring temporal roles, transmission relations, evidence provenance, and statistical context. Although the simplified SPO representation retained core entity relations, it could not fully express all of the qualifiers required by some questions. For example, assessing a source of transmission requires the source and target to be considered together with the certainty of the assessment and its supporting evidence; temporal queries must distinguish symptom onset, case reporting, and laboratory testing; and statistical queries must link numerical values to their indicators, groups, and denominators. Preserving these associations directly affects the completeness and correctness of the returned answers.

Transmission-related questions were particularly dependent on these distinctions. In dengue research-case reports, assessments of infection sources and transmission processes often combine epidemiological investigations, laboratory testing, and molecular epidemiological analyses, with conclusions that may carry different levels of uncertainty. By preserving transmission sources and targets, certainty qualifiers, evidence categories, and links to the original text, the evidence-aware representation enabled queries to distinguish transmission associations supported by identifiable evidence from inferences based on indirect clues, thereby reducing the risk of interpreting unconfirmed transmission clues as established pathways.

These findings demonstrate the practical value of preserving semantic qualifiers and source evidence in a dengue research-case knowledge graph. Restricted to core SPO facts, the same data answered fewer than half of the competency questions correctly (40.0%); the evidence-aware representation answered 92.5% of them, and returned the qualifiers and provenance needed to interpret and trace transmission-related knowledge.

The difference in competency-question performance reflects the ability of the two representations to preserve and retrieve the semantic information required by the predefined test instances. The results demonstrate practical utility within the evaluated research-case scenarios, rather than establishing superiority for every possible query or downstream epidemiological application.

## 6 Usage Notes

Users can first consult the research-case inventory to identify relevant publications through their bibliographic metadata and case identifiers. Information on outbreak periods, geographical locations, dengue virus serotypes, and research topics can then be retrieved from the associated entity, attribute, and relation records in the ontology-mapped dataset. Users can subsequently consult the class, attribute, and relation sheets for general triples covering outbreak events, cases, exposures, laboratory and vector observations, and prevention and control activities. The rule summary table records the case definitions, diagnostic thresholds, and conditions of application extracted from the original literature. When querying transmission-related knowledge, records should be retrieved together with their transmission-relation instance identifiers, supporting evidence, and source-reported uncertainty qualifiers, where available, rather than treated as isolated source–target triples. For analyses relying on specific claims or precise numerical values, users should examine the original knowledge-unit text alongside the ontology-mapped fields. Ready-to-run SPARQL query examples for the twelve competency-question categories (CQ01–CQ12), together with their query results and reference-answer comparisons, are provided in the 05_validation/4.4_usability/ directory of the data package and can serve as templates for user-defined queries.

Several properties of the dataset determine how it should be used. Records retain source information that supports traceability to the original research articles. For transmission-related assessments, the corresponding records are additionally linked, where applicable, to transmission-relation identifiers, supporting evidence, and certainty qualifiers. These links allow users to examine reported transmission assessments in their original evidentiary context. The corpus of 261 dengue research-case articles reflects the indexing coverage of Web of Science and CNKI and the geographical, temporal and topical distribution of the selected literature, and is a curated corpus rather than an exhaustive census of dengue outbreaks; because heterogeneity in study designs and reporting practices is preserved, the absence of a record reflects the limits of the corpus rather than the absence of an event or observation. Where a study reported a hypothesised infection source or an indirect epidemiological clue (such as travel history, shared exposure, viral sequence similarity, or spatiotemporal association), the instance records that assessment and the evidence on which it rests. Users can therefore follow a traceable chain from the original author’s statement to the structured record, which is the property that makes cross-case comparison of transmission evidence possible. In addition, the Fact Recall and fact-level precision estimates reported in Section 5 apply only to the 30 sampled articles and the 1,000 sampled assertions, respectively, and should not be generalised to the full corpus; users requiring complete coverage of specific fact types should combine DRC-KG with targeted manual verification of the source articles. For cross-language reuse, ontology labels are bilingual and record-level cross-language semantic mappings were validated at 96.17%; bilingual labels, aliases and definitions are provided in ontology_term_map.csv, and queries combining Chinese and English records should consult the mapping files and the original source texts for potentially ambiguous terms.

## Data Availability

The DRC-KG dataset described in this article is publicly available from Zenodo (version v1; https://doi.org/10.5281/zenodo.23902850).[41] The version-specific DOI identifies the exact dataset release described and evaluated in this study, ensuring reproducibility. The concept DOI (https://doi.org/10.5281/zenodo.23902849) represents all versions of the dataset and always resolves to the latest published version. The package includes annotation workbooks, ontology serialisations, standardised CSV tables, RDF representations, validation materials and supporting code. The research-case inventory, data dictionary and release manifests document the available data and provide guidance for reuse. The dataset is released under the Creative Commons Attribution 4.0 International licence (CC-BY 4.0).

## Code Availability

Project code and documentation for data processing, ontology mapping, graph construction and technical validation are referenced at https://github.com/syunyi6-arch/DRC-KG. An interactive demonstration is linked at https://huggingface.co/spaces/syy1210/Dengue-Research-Case-Knowledge-Graph.

## Author Contributions

X.Z. (Xueying Zhang) conceptualised the study, led the overall research design, contributed throughout the research process, including ontology development, data quality assessment and technical validation, supervised the study, and critically reviewed and revised the manuscript.

Y.S. (Yunyi Su) co-conceptualised the study, developed the annotation methodology, conducted literature screening and data curation, contributed to ontology development and semantic mapping, coordinated data validation, and drafted the original manuscript.

S.C. (Shuyan Cai) contributed to the study design and methodological guidance, supervised the epidemiological interpretation and quality assessment of the dataset, contributed to drafting the original manuscript, and reviewed and revised the manuscript.

N.W. (Na Wei) contributed to the research methodology, provided guidance on epidemiological knowledge representation and transmission-related evidence assessment, and reviewed and revised the manuscript.

B.H. (Bing Han) contributed to data preprocessing, software development, knowledge graph construction, visualisation, and technical validation.

H.L. (Hanyou Liu) contributed to literature screening, corpus annotation, data curation, and annotation quality review.

C.C. (Chunyang Chen) contributed to ontology mapping, semantic consistency checking, structured data processing, and knowledge graph validation.

P.Y. (Peng Ye) contributed to methodological development, ontology modelling, technical evaluation, and manuscript review and editing.

J.C. (Jiayi Chen) contributed to the epidemiological interpretation of research cases, assessment of transmission-related evidence, domain-specific validation, and manuscript review.

All authors reviewed and approved the final manuscript.

## Competing Interests

The authors declare no competing interests.

## Funding

This work was supported by National Key Research and Development Program of China (grant no. 2024YFB3909002).

## Additional Information

Correspondence and requests for materials should be addressed to Shuyan Cai or Na Wei.